\documentclass{article}

\PassOptionsToPackage{compress}{natbib}

     \usepackage[preprint]{tackling_climate_workshop_style}

\usepackage[utf8]{inputenc} 
\usepackage[T1]{fontenc}    
\usepackage[hidelinks]{hyperref}       
\usepackage{url}            
\usepackage{booktabs}       
\usepackage{amssymb}
\usepackage{amsfonts}       
\usepackage{nicefrac}       
\usepackage{microtype}      
\usepackage{amsfonts}
\usepackage{amsmath}

\usepackage{amsthm}         
\usepackage{nicefrac}       
\usepackage{microtype}      
\usepackage{lipsum}
\usepackage{tablefootnote}
\usepackage{fancyhdr}       
\usepackage{graphicx}       
\graphicspath{{media/}}     

\theoremstyle{plain}

\newcommand{\eps}{\varepsilon}

\title{Beware of Sharp Minima: Loss Landscape Geometry Predicts the Generalizability of Hydrological Models}

\author{%
  Max Nghiem Lee \\
  Department of Data Science, Stanford University \\
  \texttt{maxnlee@stanford.edu} \\
   \And
  Joseph Janssen \\
  Department of Geophysics, Stanford University \\
  \texttt{janssenj@stanford.edu} \\
  \And
  Ching-Yao Lai \\
  Department of Geophysics, Stanford University \\
  \texttt{cyaolai@stanford.edu} \\
}

\begin{document}

\maketitle

\begin{abstract}
In hydrology, many parameter configurations exhibit comparable performance on training data, but a (seemingly random) subset of these fail to generalize under climate change, leading to poor post-deployment performance. In this paper, we aim to demonstrate that this failure to generalize may be a result of the underlying structure of the loss landscape at these local extrema. Specifically, we hypothesize that parameter sets at sharp minima have poor generalization ability while parameter sets at flat minima have strong generalization ability. While optimizing for flat minima has gained significant attention in computer science—most notably through algorithms like Sharpness-Aware Minimization (SAM)—these techniques remain largely unexplored in the hydrology community. We evaluate the effectiveness of SAM in finding more generalizable deep learning models using the CAMELS dataset, a standard benchmark in hydrology. By demonstrating the link between flat solutions and improved test accuracy, our work highlights practical, easily implementable methods that hydrologists can use to improve model generalization.
\end{abstract}

\section{Introduction}

Machine learning has transformed hydrologic modeling, with architectures such as long short-term memory (LSTM) networks achieving remarkable predictive performance across a wide range of catchments \citep{kratzert2019towards,nearing2024global,lees2021benchmarking}. Yet strong predictive accuracy does not necessarily imply robust generalization, particularly as hydrologic systems are pushed beyond the climatic conditions represented in training data. Under climate change, such distribution shifts have been shown to expose physically implausible behavior that is difficult to diagnose from conventional performance metrics alone \citep{wi2022assessing,yang2021reliability}, which motivates a broader examination of how and why such models fail to generalize. While much attention has focused on model architecture and input information \citep{ghimire2021streamflow,koya2024temporal,wang2024mass,liu2026geospatial,heudorfer2026better,sawadekar2025improving}, the way in which we optimize our models provides another independent avenue for improvement.

Hydrology has benefited enormously from importing mature ideas from the broader machine-learning literature, with the adoption of LSTMs in rainfall–runoff modeling close to 20 years after their initial release, being a prominent example \citep{kratzert2018rainfall,hochreiter1997long}. Motivated by this history, we examine sharpness-aware minimization (SAM), an extremely popular paradigm in the machine learning literature that has yet to be referenced by hydrologists.

The central premise is that robustness depends not only on the training loss for a particular parameter set, but also on the structure of the surrounding loss landscape. A trained network is one of many models with similar calibration performance, but a climatic shift may change which of these models remain effective. Indeed, the generalization gap theoretically decreases as sharpness decreases \citep{foret2021sam} and sets of near-optimal models can remain stable under small distribution shifts, such that models performing well before a shift may remain competitive afterward \citep{hsu2025double}. We therefore ask whether biasing optimization toward flatter regions of the loss landscape improves the generalization of rainfall--runoff LSTMs under climate change.

\section{Methods}

\subsection{Data}
Our input data comes from CAMELS \citep{addor_camels_2017}, which contains 35 years of daily basin-specific atmospheric data, 30 static catchment attributes, and ground-truth streamflow data across 671 basins (see Appendix \ref{app:data_methods}). The data is split across training (1 Oct 1980 $-$30 Sep 1995), validation
(1 Oct 1995$-$30 Sep 1999), and test (1 Oct 1999$-$30 Sep 2014) periods. Over this period, median basin temperature rose $0.3$C, while streamflow fell 4.4\%.

\subsection{Models and training}
We train a standard LSTM model containing $P=85{,}121$ parameters, denoted $\boldsymbol{w}\in \mathbb{R}^P$, on all 671
CAMELS basins using the NeuralHydrology package \citep{kratzert2019towards}. We aim to compare two optimizers: \textbf{Adam}
\citep{kingma2017adammethodstochasticoptimization} (the standard across hydrology) and \textbf{SAM} \citep{foret2021sam}, in order to investigate if flat optima relate to generalizability in hydrology. Training minimizes the basin-standardized objective of \citet{kratzert2019towards}, $L(w) = |V|^{-1}\sum_{(b,t)\in V}(\hat{y}_{bt}-y_{bt})^2/(\sigma_b+0.1)^2$, where $\sigma_b$ is the standard deviation of discharge in basin $b$'s training period, $V$ is the set of training data, and $\hat{y}_{bt}$ is the model's predicted discharge and $y_{bt}$ the observed discharge for basin $b$ at time $t$. Ultimately, the SAM optimizer aims to find a set of LSTM parameters $\boldsymbol{w}$ that stay low-loss even under the worst-case small perturbation $\boldsymbol{\eps}$ within radius $\rho$, by optimizing:
$$\min_{\boldsymbol{w}}\;[\max_{\|\boldsymbol{\eps}\|_2 \leq \rho} L(\boldsymbol{w}+ \boldsymbol{\eps}) + \lambda\|\boldsymbol{w}\|_2^2],$$
which was derived as a simplification on a bound of the generalization error \citep{foret2021sam}. 
Skill is reported as Nash--Sutcliffe efficiency (NSE) defined in Appendix~\ref{app:data_methods} (same as $R^2$). 
We follow the standard Adam learning rate schedule: initially $\eta=10^{-3}$ \citep{hess-25-2045-2021}, then halved when validation loss doesn't improve for $5$ epochs. We independently verified this as the best on our data split.  We then did a simple grid search for SAM and found that the parameter set ($\eta=3 \times10^{-4}, \rho=0.05$) worked the best and therefore was set for the rest of our experiments ($7$ seeds total per method). We set the regularization parameter $\lambda=0$ to isolate the effect of the sharpness penalty (see Appendix~\ref{app:data_methods}). The validation period is used only to select our best parameter weights, $\boldsymbol{w}$, at the minimum validation loss epoch and to do early stopping if NSE stagnates.
We reached a median test NSE of $0.733$ on Adam,
comparable to published LSTM results on CAMELS \citep{feng2020enhancing,li2022regionalization,kratzert2019towards}, and the slight differences can be attributed to differences in data splits. 

\subsection{Sharpness and generalization}
We choose four metrics to quantify sharpness, focusing on two here (others defined in Appendix~\ref{app:sharp-other-def})
\[
\text{random-direction sharpness $\triangleq$ }\;
\frac{L(\boldsymbol{w}{+}\alpha d)+L(\boldsymbol{w}{-}\alpha d)}{2L(\boldsymbol{w})};
\quad
\varepsilon\text{-sharpness $\triangleq$ }\;
\frac{L(\boldsymbol{w}{+}\boldsymbol{\varepsilon})}{L(\boldsymbol{w})} 
\text{, for}\;\;
\boldsymbol{\varepsilon} = \rho\,\frac{\boldsymbol{g}}{\lVert \boldsymbol{g} \rVert},
\]
where $\boldsymbol{g} \triangleq \nabla_{\boldsymbol{w}} L(\boldsymbol{w})$ is the loss gradient at $\boldsymbol{w}$.
Motivated by \citet{li2018visualizing}, we define random-direction sharpness using the symmetric loss ratio along filter-normalized random directions, $\boldsymbol{d}$, scaled by step size $\alpha$. Specifically, $\boldsymbol{d}$ is rescaled to match the norm of the corresponding filter in $\boldsymbol{w}$ and $\alpha=0.1$, while biases are left unperturbed. This scaled version of random-direction sharpness results in a fairer comparison across loss landscapes and is thus arguably more important \citep{li2018visualizing}. Our $\varepsilon$-sharpness measure is based on SAM's neighborhood loss, with $L(\boldsymbol{w}{+}\boldsymbol{\varepsilon})$ serving as an approximation to the worst-case loss within the $\ell_2$-ball of radius $\rho$ around $\boldsymbol{w}$ \citep{foret2021sam}. We use $\rho=0.05$ throughout.

The $\textbf{generalization gap} \triangleq\mathrm{NSE}_{\text{train}} - \mathrm{NSE}_{\text{test}}$, as defined in \citet{goodfellow2016deep}, is measured per basin and aggregated
as the median of the 671 paired per-basin differences. 

\section{Results}
\label{sec:results}
\subsection{SAM improves accuracy, shrinks the generalization gap, and finds flatter minima}
SAM attains higher test NSE on all seeds (median $0.7326 \rightarrow 0.7439$, see Table~\ref{tab:skill}), and the gain
is more pronounced in geographic regions with low predictability (see Fig.~\ref{fig:map}). The basins in the lower 5\% quantile of NSE increase by
$0.046$ NSE, roughly four times the median gain, and the share of basins with negative test NSE falls from $2.2\%$ to $1.3\%$ (15 to 9 basins) across all seeds (see Fig.~\ref{fig:cdf}). The generalization gap is correspondingly smaller for SAM on all seeds (median $0.105 \rightarrow 0.083$).  \emph{Training} NSE is extremely similar between the two optimizers (mean paired difference $=-0.002$), and \emph{validation} NSE improves slightly ($+0.010$) with SAM, so the improvement is related to transferability rather than fit.

As with measures of generalization, SAM also improves its random-direction sharpness ($1.401 \rightarrow 1.188$). SAM further lowers another sharpness measure; the largest (Lanczos-estimated) Hessian eigenvalue, $\lambda_1$, which is again smaller across all seeds (median $3.93 \rightarrow 2.97$; visualized in Fig.~\ref{fig:fan} and explained in Appendix \ref{app:sharp-other-def}). SAM therefore consistently increases multiple measures of generalizability in comparison to Adam while also consistently finding flatter solutions as measured by multiple measures of sharpness (see Fig. \ref{fig:q2}). Interestingly, neural networks trained by SAM are far away from those trained by Adam in weight space, as the weight norms decreased significantly $152 \rightarrow 89$ (note that this happened despite us not including a weight norm penalty for SAM).

\begin{table}[!h]
\centering
\small
\begin{minipage}[t]{0.48\linewidth}
\centering
\caption{Adam versus SAM. \textbf{Bold} indicates statistical significance at $p<0.01$. }
\label{tab:skill}
\begin{tabular}{lcc}
\toprule
 measure & Adam & SAM \\
\midrule
test NSE median        & 0.733  & \textbf{0.744} \\
test NSE q05 basins          & 0.270  & \textbf{0.316} \\
basins with NSE $<0$   & 2.24\% & \textbf{1.34\%} \\
generalization gap & 0.105 & \textbf{0.083}  \\
\midrule
$\lVert w \rVert $ & $152$ & $\mathbf{89}$ \\
random-dir sharpness & $1.401$ & $\textbf{1.188}$ \\

\bottomrule
\end{tabular}
\end{minipage}\hfill
\hfill
\begin{minipage}[t]{0.48\linewidth}
\centering
\caption{Spearman $r_s$ over the generalization gap and test error $(1-R^2)$, evaluated over four sharpness measures and weight norm. \textbf{Bold} implies $p<0.01$.}
\label{tab:q2}
\begin{tabular}{lcc}
\toprule
measure & generalization gap & test error\\
\midrule
random-direction  & $\mathbf{0.807}$ & $\mathbf{0.873}$ \\
$\varepsilon$-sharpness & $-0.011$ & $-0.121$ \\
$\lambda_1$       & $0.385$ & $\mathbf{0.723}$ \\
$\mathrm{tr}(H)$  & $0.495$ & $0.468$ \\
\midrule
$\lVert w \rVert $ & $\mathbf{0.846}$ & $\mathbf{0.881}$ \\

\bottomrule
\end{tabular}
\end{minipage}
\end{table}


\subsection{Loss landscape flatness and generalizability are correlated}
\begin{figure}[t]
\centering
\includegraphics[width=\linewidth]{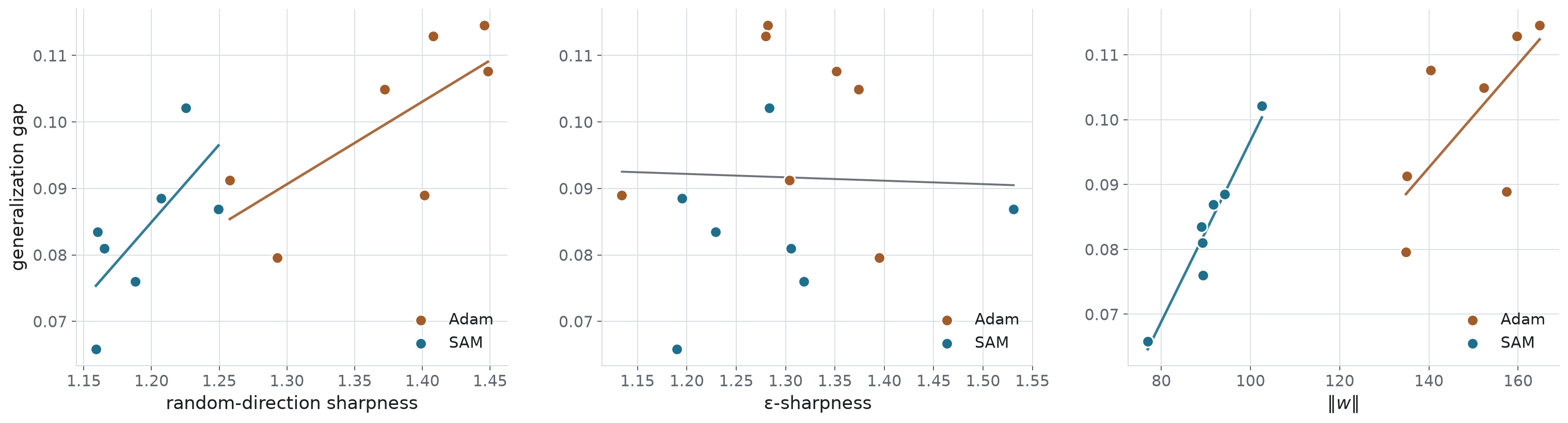}
\caption{Sharpness versus generalization gap, $n=14$. Only
the sharpness measure differs between the panels. \textbf{Left:} random-direction sharpness ($r_s=0.807$). \textbf{Center:} $\varepsilon$-sharpness ($r_s=-0.011$). \textbf{Right:} weight norm ($r_s=0.846$ overall, $0.75$ Adam, $0.86$ SAM).}
\label{fig:q2}
\end{figure}

Across our $n=14$ models, random-direction sharpness correlates with the generalization gap at
$r_s = 0.807$ ($p<0.01$; Fig.~\ref{fig:q2}, left) and with test error at $r_s=0.873$ ($p<0.01$). The former falls to $r_s = 0.698$
($p<0.01$) when controlling for $L(\boldsymbol{w})$. The sharpness-gap correlation is not carried by any single model as deleting one point in turn leaves $r_s \in [0.76, 0.90]$. Importantly, the strong correlation is also relatively invariant to the chosen $\alpha$.
Separating by each optimizer decreases correlation slightly but $r_s$ still stays above $0.7$ for random direction sharpness versus generalization gap across both optimizers (Fig.~\ref{fig:q2}). Like random-direction sharpness, $\lambda_1$ correlates with test error $(r_s=0.72)$ well, though the other sharpness metrics ($\mathrm{tr}(H)$, $\varepsilon$-sharpness) have far weaker correlations with generalizability. Neither $\varepsilon$-sharpness nor $\mathrm{tr}(H)$ separates Adam from SAM (4/7 seeds, $p=0.89,\;p=0.36$). This might be due to $\lVert \boldsymbol{g} \rVert$ predicting $81\%$ of the variance
in $\varepsilon$-sharpness (Pearson $r=0.898$) and 88\% when it is not normalized ($r=0.938$).

As shown in Table \ref{tab:q2}, the norm of the weights is an even better predictor of generalizability compared to random-direction sharpness. At first glance, smaller weight norm seems like an alternative mechanism that allows SAM to produce better solutions, however several additional experiments point to random direction relative sharpness as the more likely driver of generalizability increases rather than weight norm. First, we sweep over weight-decaying values ($\lambda \in \{3 \times 10^{-7}, 10^{-6}, 3 \times 10^{-6}\}$) for Adam and found through experiments over multiple seeds that test NSE remains very close to the $0.733$ NSE observed in Table \ref{tab:skill}, while ||w|| values range from $41-165$, so purely intervening on decreasing weights does not seem to have an effect on generalization. Second, within SAM, we found that decreasing $m$ (i.e., the number of samples used to compute worst-case perturbation) could lead to both increased weight norm and increased generalizability. Specifically, when decreasing $m$ from 256 (default) to $m=32$, median test NSE increased from 0.746 to 0.751, while the weight norm increased from 89 to 114 and random-direction sharpness decreases. These experiments suggest that the weight scale is only a correlate with test skill and not a cause.

\begin{figure}[t]
\centering
\includegraphics[width=\linewidth]{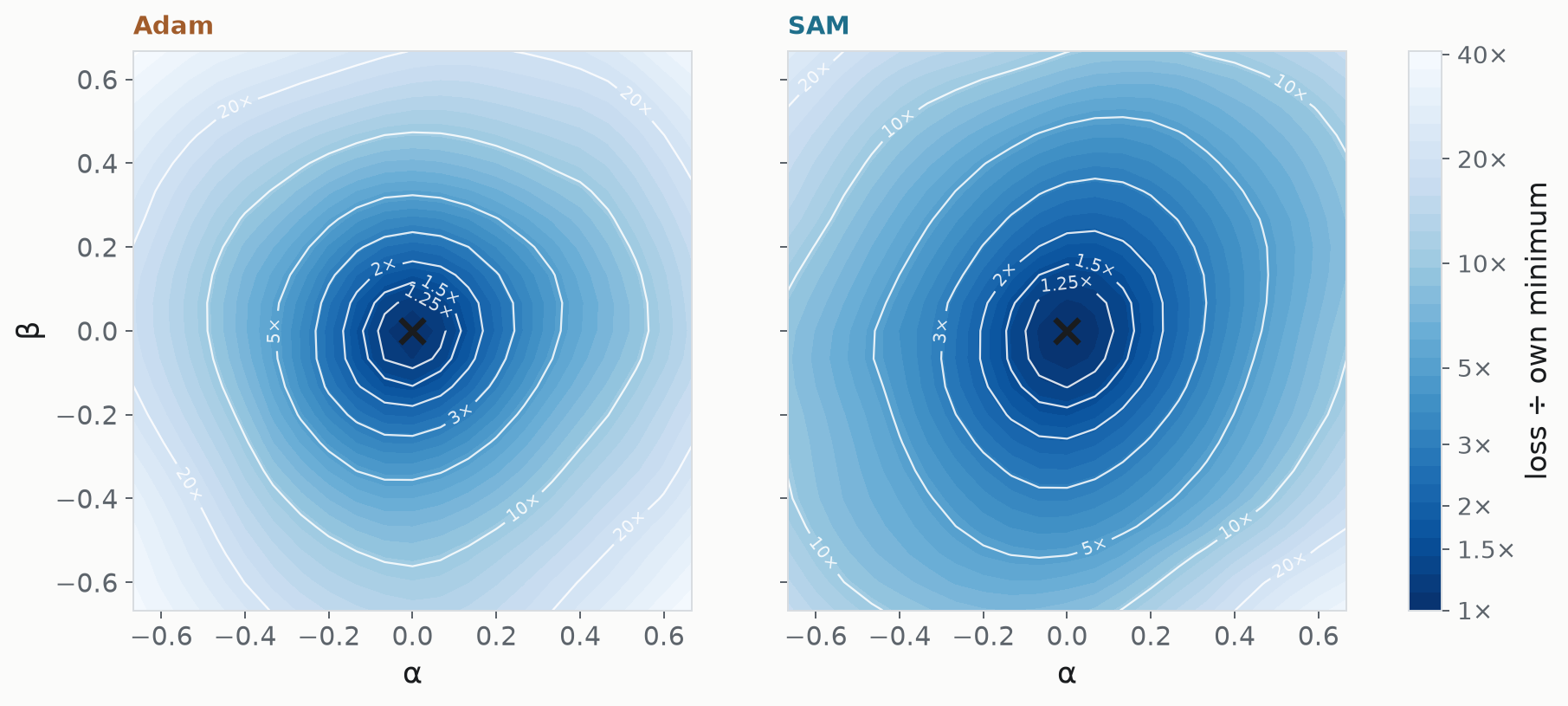}
\caption{Loss surface of the training period, averaged over 10 random two-dimensional planes (4 planes on seed 0, 2 each for seeds 1-3). Visualized using the function: $L(\alpha,\beta)=\frac{L(\boldsymbol{w} + \alpha d_1 + \beta d_2)}{L(\boldsymbol{w})}$ \citep{li2018visualizing}, where $L(\boldsymbol{w})= 0.0198$ for Adam and $L(\boldsymbol{w})=0.0172$ for SAM. The region within $2\times$ of the minimum covers 5\% of
the plotted plane for Adam and 9\% for SAM. }
\label{fig:contour}
\end{figure}


\section{Conclusions and future work}

This paper represents the first work that demonstrates that the optimization algorithm we use can have a sizable effect on the generalization capabilities of hydrological deep learning models. In particular, we find that sharper solutions in the loss landscape can significantly reduce generalizability. Optimization algorithms such as SAM search for flat solutions and seem to generalize better than Adam in exchange for an increase in computational cost.

These preliminary results open up many further paths of inquiry. For example, while transformers have been shown to underperform LSTMs in hydrology applications \citep{liu2024probing}, this may in part be due to transformers being especially vulnerable to sharp minima \citep{ilbert2024samformer}. Further, it would be interesting to see how the sharpness-generalization relationship and/or the characteristics of the loss landscape changes as we add data through Caravan \citep{kratzert2023caravan} or increase model size through more layers or a wider net. Other works suggest SAM improves generalizability more in larger networks compared to small ones \citep{shin2023critical}, and we know that increased data improves generalization \cite{wi2022assessing}, so perhaps adding data has a smoothing effect on the loss landscape. Finally, and perhaps most importantly, future work should investigate if the flatter, more generalizable solutions behave in a more physically realistic way under climate change (i.e., are they more likely to get the right answers for the right reasons).

\begin{ack}
We thank the Stanford Woods Institute for the Environment for providing funding for Max Lee through the MUIR program. Joseph Janssen was funded through the Thompson Postdoctoral Fellowship. Code is available at \url{https://github.com/HydroML/SharpnessAware}
\end{ack}

\bibliographystyle{unsrtnat}
\bibliography{references}

\appendix

\section{Related work}

The difficulty of transferring calibrated hydrologic models across climatic conditions is well established. \citet{andreassian2012all} distinguished the mathematical optimum for a particular calibration period from a hydrological optimum capable of representing a catchment across the climatic forcings of interest. Related work has sought stable parameters through regions of near-equivalent performance \citep{niel2003study} or by selecting parameter sets that remain close to the optimum across multiple sub-periods \citep{gharari2013approach}. Using a multi-objective analysis, \citet{fowler2016simulating} showed that conventional split-sample calibration can fail to identify robust parameter sets even when they exist within the model structure. In urban hydrology, \citet{sytsma2022quantifying} found errors of up to 60\% when parameters were transferred across climate and land-cover conditions.

These findings are closely connected to equifinality: many parameterizations can reproduce similar streamflow while representing markedly different internal processes \citep{khatami2019equifinality}. Thus, selecting a single high-performing solution does not guarantee either process fidelity or robustness under change. \citet{bardossy2008robust} addressed this problem using data depth, favoring parameters near the center of a set of well-performing solutions rather than its boundary. Their HBV experiments demonstrated improved temporal transferability and reduced sensitivity to observational error. Our work follows the same broad principle of preferring solutions surrounded by other good solutions, but applies it directly to neural-network optimization and explicitly examines the resulting loss-landscape geometry. \citet{yang2026adversarial} investigated the impacts of adversarial attacks on LSTMs and HBV. While they computed the perturbation on the data that leads to the maximum increase in loss in order to quantify robustness, we compute the perturbation on the model parameters that leads to the maximum increase in loss and use it to increase generalizability.

Outside hydrology, SAM has improved performance in time-series applications. \citet{park2023fast} developed an efficient sharpness-aware training procedure for periodic time-series classification and forecasting, while \citet{ilbert2024samformer} used SAM to help a lightweight Transformer escape poor minima and improve multivariate long-term forecasts. However, whether sharpness-aware training improves rainfall--runoff predictions under climatic distribution shift remains unexplored. We address this gap while holding the model architecture and input information fixed, thereby isolating the effect of the optimization procedure.

\section{Data and methods continued}
\label{app:data_methods}

We used the CAMELS dataset, utilizing 6 dynamic variables: precipitation, potential evapotranspiration, mean air temperature, shortwave radiation, vapour pressure, and day length. 
We also used 30 static catchment-specific attributes \citep{addor_camels_2017}. 

Our SAM optimizer minimizes the loss function proposed by \citet{foret2021sam}:
$$\max_{\|\boldsymbol{\eps}\|_2\leq \rho }[L_\mathcal{S}(\boldsymbol{w}+\boldsymbol{\epsilon}) - L_\mathcal{S}(\boldsymbol{w})] + L_\mathcal{S}(\boldsymbol{w}) + h(\|\boldsymbol{w}\|_2^2/\rho^2).$$ Then, to standardize across Adam and SAM optimizers, we set $h=0$ (no $\boldsymbol{w} \;\ell_2$-norm penalty). We can then cancel out the two $L_\mathcal{S}(\boldsymbol{w})$ terms to give us our final function that we optimize:
$$\min_{\boldsymbol{w}}\;[\max_{\|\boldsymbol{\eps}\|_2 \leq \rho} L_\mathcal{S}(\boldsymbol{w}+\boldsymbol{\eps})].$$

Model skill is reported per basin $b$ as Nash-Sutcliffe efficiency (NSE) according to:
\[
\mathrm{NSE}_b = 1-\frac{\sum_t (\hat{y}_{bt}-y_{bt})^2}
                        {\sum_t (y_{bt}-\bar{y}_b)^2},
\]
where $y_{bt}$ is observed discharge, $\hat{y}_{bt}$ is the prediction, $\bar{y}_b$ is the mean observed discharge for that basin over the period being scored, and $t$ runs over that basin's valid days. A model's reported NSE on a given run is the median across the basins. 

\section{Sharpness measures continued}
\label{app:sharp-other-def}

Since the random-direction sharpness measure is the most investigated method in this paper, we will go more in-depth into this method (written again here):
\[
\text{(1-d) random-direction sharpness $\triangleq$ }\;
\frac{\bigl[L(\boldsymbol{w}{+}\alpha \boldsymbol{d})+L(\boldsymbol{w}{-}\alpha \boldsymbol{d})\bigr]}{2L(\boldsymbol{w})}
\]

Though this specific formula is not used by \citet{li2018visualizing}, this method is still extremely similar to theirs as we also use random vectors $\boldsymbol{d}$ and  filter-normalize them. Specifically, this means that for each probe of our best parameter set $\boldsymbol{w}$, we sample a random Gaussian vector, $\boldsymbol{d}$, with dimensions compatible with $\boldsymbol{w}$. 
Let $\boldsymbol{W}^{(\ell)}$ be the weight tensor of layer $\ell$, reshaped to $(n_\ell, \cdot)$ where row $i$ collects the parameters that produce output unit $i$, and let $\boldsymbol{d}^{(\ell)}_i$ be the corresponding slice of the sampled Gaussian. Independently for every $(\ell, i)$ we set
$$\boldsymbol{d}^{(\ell)}_i \leftarrow\; \frac{\boldsymbol{d}^{(\ell)}_i}{\lVert \boldsymbol{d}^{(\ell)}_i\rVert_F}\;\bigl\lVert \boldsymbol{w}^{(\ell)}_i \bigr\rVert_F ,$$
so that the perturbation applied to a unit is proportional to that unit's own weight norm. Rows with $\lVert \boldsymbol{w}^{(\ell)}_i\rVert_F = 0$ receive $\boldsymbol{d}^{(\ell)}_i = 0$. Bias is not changed. Symmetrizing cancels the first-order term, so the probe responds to curvature rather than slope. This is similar to the 2-directional probe
\[
\text{(2-d) random-direction loss $\triangleq \frac{L(\boldsymbol{w} + \alpha \boldsymbol{d}_1 + \beta \boldsymbol{d}_2)}{L(\boldsymbol{w})},$}
\]
where $\boldsymbol{d}_1, \boldsymbol{d}_2$ are two independently sampled, filter-normalized random directions (constructed as above), and $\alpha, \beta$ are their respective scalar coefficients.
This keeps the same filter normalization as the 1-d version, but perturbs $\boldsymbol{w}$ in a way that can be visualized in $(\alpha,\beta)$ (though Fig.~\ref{fig:contour} only shows $(\alpha,\beta)\in{(-\frac{2}{3},\frac{2}{3})}$, representing the portion of the model's own $\|\boldsymbol{w}\|$ that $(d_1,d_2)$ is perturbed from $\boldsymbol{w}$. Since all vectors are sampled independently, this reliably shows minima width (in filter-normalized units) and not specific shape, which could vary greatly depending on specific generated planes.

Now, we move to other methods such as Hessian information and how we estimate it. First, let's define $H(\boldsymbol{w}) \triangleq \nabla_{\boldsymbol{w}} \boldsymbol{g}=\nabla_{\boldsymbol{w}}^2 L(\boldsymbol{w})$. Then,
\[
\lambda_1 \triangleq \lambda_{\max}\bigl(H(\boldsymbol{w})\bigr),
\qquad
\mathrm{tr}(H) \triangleq \sum_{i=1}^{P}\lambda_i
= \mathbb{E}_{z}\bigl[z^{\top}H z\bigr],\;\; z\in\{-1,+1\}^{P}
\]
The entire $H$ is never formed ($7.2\times10^{9}$ entries). Instead, we take $\lambda_1$ as the top Ritz value
of 20 Lanczos iterations with full reorthogonalization \citep{lanczos1950iteration} (without which the Krylov basis loses orthogonality and spurious eigenvalues appear) and
$\mathrm{tr}(H)$ by Hutchinson's estimator \citep{hutchinson1989stochastic} over 40
Rademacher random probe vectors. 

We define: $\lVert \boldsymbol{w} \rVert \triangleq \Bigl(\textstyle\sum_{j=1}^{P} \boldsymbol{w}_j^2\Bigr)^{1/2}$ where $\lVert \boldsymbol{w} \rVert$ is the standard $\ell_2$ norm, which is included in \cite{foret2021sam} to bound the generalization gap, $\boldsymbol{w}_j$ denotes the j-th component of $\boldsymbol{w}$ and $P$ is the total parameter count. Though to standardize the comparison between optimizers, we did not include any $\ell_2$-regularization for our primary Adam/SAM experiments.

\section{Additional plots and experiments}
\label{sec:addl-exp}

SAM's benefit is also known to depend on
overparameterisation \citep{shin2023critical}, and we observed the same dependence. In similar experiments done on two low-dimensional conceptual hydrological models (GR4J and SIXPAR, 4--6 parameters), selecting for flatness gave no out-of-sample improvement. Those results are not shown here, but they restrict our claim to overparameterised models.

\begin{figure}[h!]
\centering
\includegraphics[width=\linewidth]{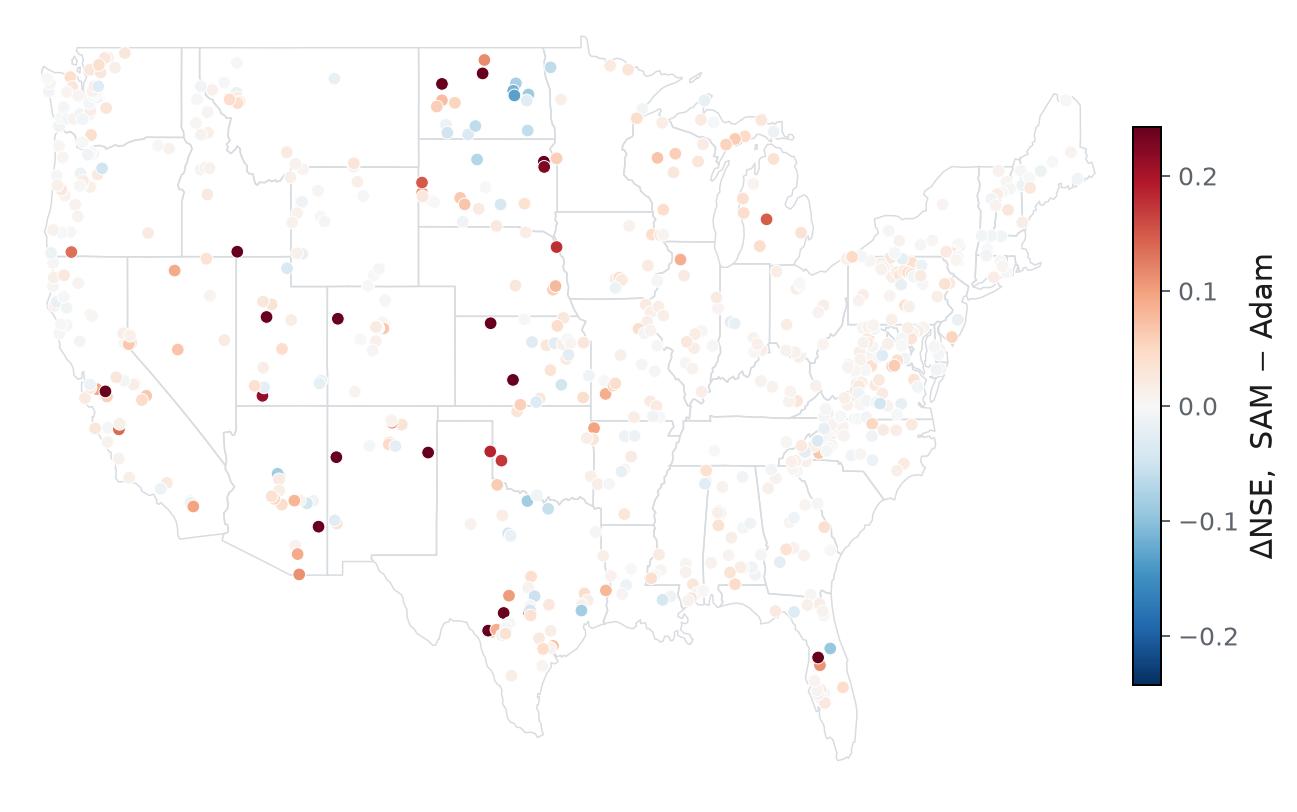}
\caption{$\mathrm{NSE}_{\text{SAM}}-\mathrm{NSE}_{\text{Adam}}$, mean
over the 7 seed-matched pairs, then median across basins ($\Delta$NSE $+0.011$). SAM achieves higher NSE in 72\% of basins. NSE gains are also noticeable in more
arid catchments ($r_s=0.21$).}
\label{fig:map}
\end{figure}

\begin{figure}[h!]
\centering
\includegraphics[width=\linewidth]{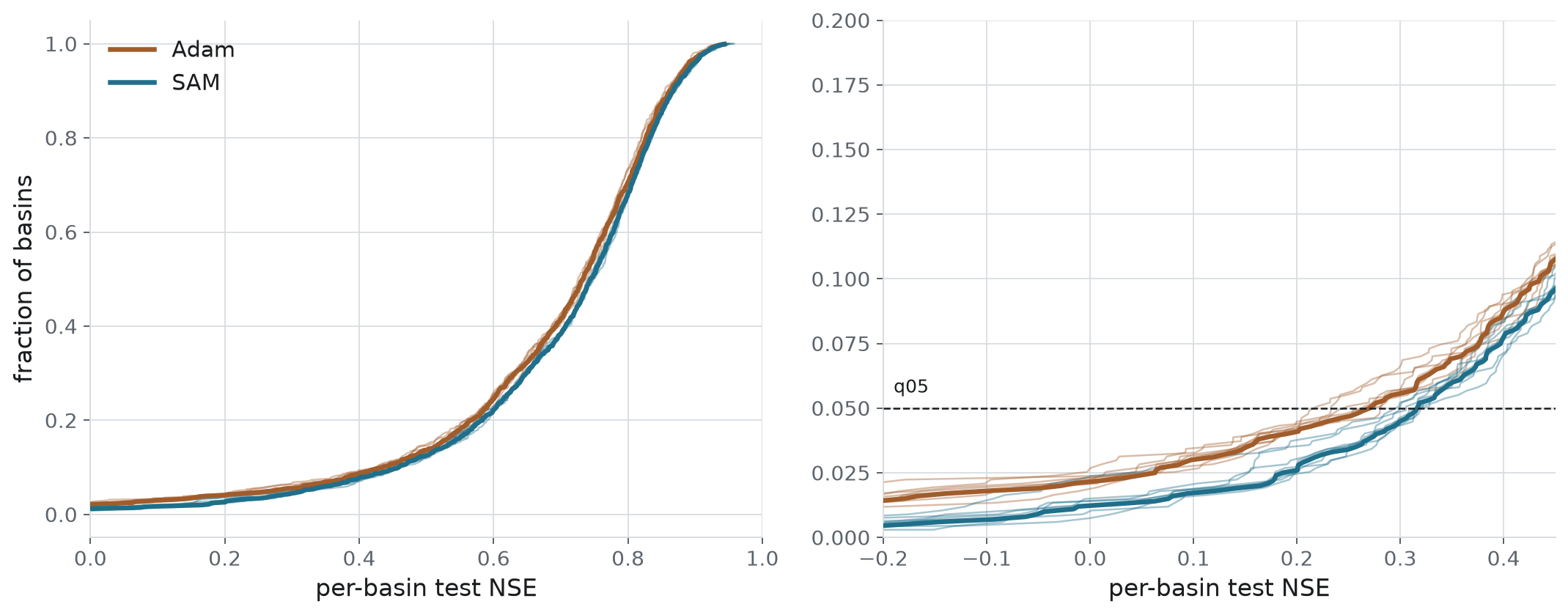}
\caption{CDF of per-basin test NSE over the 671 basins. SAM sits shifted to the right (more models perform better) of Adam. Thin lines are the
14 models and the bold lines are the quantile-wise median across the 7 seeds. \textbf{Left:} all basins where $\text{NSE}\ge0$ ($2.24\%$ not shown for Adam, $1.34\%$ for SAM). \textbf{Right:} the failing tail, where the curves separate; the dashed line is
$y=0.05$, at which q05 is read.}
\label{fig:cdf}
\end{figure}

\begin{figure}[h!]
\centering
\includegraphics[width=\linewidth]{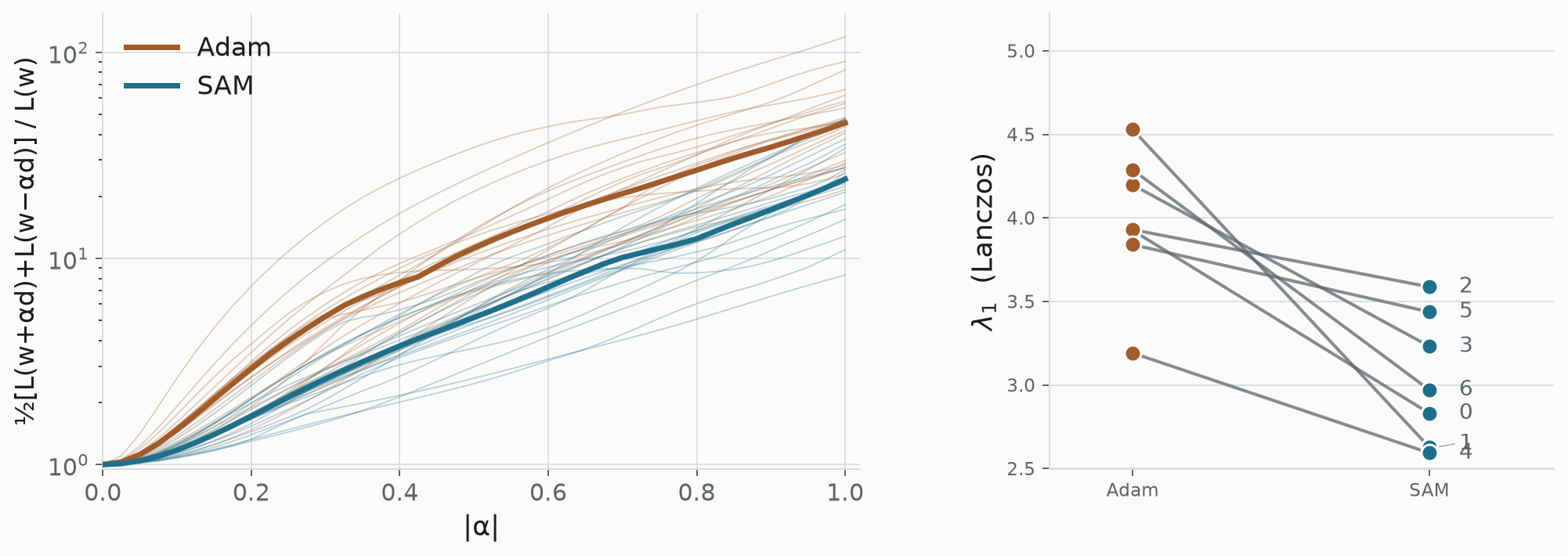}
\caption{\textbf{Left:} loss along
every sampled filter-normalized direction for 45 slices over 14 checkpoints, relative to
each model's own minimum. Adam's fan sits  higher (sharper on
average) over random directions \textbf{Right:} largest Hessian
eigenvalue $\lambda_1$ (Lanczos), paired per seed.}
\label{fig:fan}
\end{figure}

\end{document}